# Language or Corpus? A Controlled Benchmark of Handcrafted and Pretrained Speech Representations for Cross-Lingual Emotion Recognition

M Azeem ud din Babar[a], Syeda Qanitah Naqvi[b], Haider Javed[a], Hafiz Arslan Ramzan[a,*], Sadia Ramzan[c], Ilyos Kuldoshev[d]

[a] *School of Electrical Engineering and Computer Science, National University of Sciences and Technology, Islamabad, Pakistan*

[b] *Department of Computer Science, National University of Modern Languages, Islamabad, Pakistan*

[c] *Department of Computer Science, Emerson University, Multan, Pakistan*

[d] *Department for organizing scientific research activities, Tashkent State University of Economics, Tashkent, Uzbekistan*

* Corresponding author. E-mail: arslan.ramzan@seecs.edu.pk

## Abstract

Speech emotion recognition (SER) systems lose much of their accuracy when they meet a corpus or language that was absent from training, yet the cause of this loss remains disputed. This study benchmarks eight emotional speech corpora in five languages (11,282 clips, four emotion classes) using handcrafted eGeMAPS descriptors, frozen WavLM-base+, XLS-R 300M, Whisper-small and emotion2vec-base representations, fine-tuned variants of two encoders, and a late-fusion ensemble under within-corpus, cross-corpus and leave-one-language-out (LOLO) protocols. Every result is reported under a strict protocol that uses no target information and after label-free per-corpus standardisation. Same-language source-target pairs are no easier than cross-language pairs (Holm-corrected $p = 0.81$-$0.89$), so corpus effects, not language mismatch, dominate the loss. Under an identical probe, Whisper-small reaches 70.05% unweighted average recall (UAR) in strict LOLO evaluation and outperforms WavLM-base+ (62.30%) on all eight corpora (Holm-corrected $p = 0.023$), whereas its lead over XLS-R (66.42%) is not statistically reliable. The emotion-specific encoder emotion2vec-base reaches only 59.38%. Fine-tuning needs 50 to 150 times more training time without improving on frozen probes, and a domain-adversarial head has no measurable effect. Label-free standardisation adds 4.8 to 10.3 points to every frozen backbone, and late fusion of Whisper and XLS-R reaches 77.3% UAR under it. SHAP cue rankings of handcrafted descriptors agree poorly across corpora (Spearman $\rho = 0.03$–$0.13$). Code, metadata and results are released for reproducibility.

# 1. Introduction

Speech carries emotional information through prosody, voice quality and spectral colouring, and automatic speech emotion recognition (SER) has become a building block for affect-aware assistants, call-centre analytics, tutoring systems and the monitoring of mental health (Akçay & Oğuz, 2020; Wagner et al., 2023). Within a single corpus, modern speech encoders reach high accuracy. The same systems degrade sharply when the test corpus differs from the training corpus, because recording conditions, speaker pools, elicitation scripts and annotation practice all change at once (Schuller et al., 2010; Ma et al., 2024a). Practical deployments rarely match the corpus on which a model was trained, so the size and the cause of this degradation are central questions for the field.

A common reading of the cross-corpus gap holds that language is the main barrier. A model trained on English acted speech is expected to struggle on German or Urdu because phonetic inventories and prosodic conventions differ, and several recent studies therefore examine cross-lingual transfer directly, either by comparing self-supervised models with human listeners (Han et al., 2024) or by anchoring the layers that transfer best across languages (Upadhyay et al., 2024). An alternative reading attributes most of the loss to corpus-level factors such as the microphone, the room, the speaker pool and the elicitation script. If the alternative is correct, transfer between two corpora of the same language should fail just as often as transfer between two languages. Existing benchmarks rarely separate the two explanations with matched same-language and cross-language source–target pairs, although the distinction decides whether collecting data in more languages or controlling recording conditions will pay off.

Two further issues complicate the comparison of published systems. First, the ranking of pretrained backbones is unsettled. SER Evals reports that Whisper, an encoder trained for speech recognition, outperforms dedicated self-supervised models in cross-lingual SER (Osman et al., 2024), a 2025 analysis argues that benchmarks have overlooked models pretrained for paralinguistic tasks (Phukan et al., 2025), and large multi-corpus toolkits compare many models but with different downstream heads (Ma et al., 2024a). Rankings obtained with different heads and without formal statistics are hard to interpret. Second, standardising features with statistics from the target corpus requires no labels, but it turns an inductive evaluation into a transductive one, and its contribution is almost never reported apart from the strict result. A reader of a leaderboard therefore cannot tell whether a gain originates from a better representation or from a normalisation step that any system could apply.

This paper addresses these gaps with a single controlled setup that covers eight corpora in five languages and four shared emotion classes. The study compares handcrafted eGeMAPS descriptors (Eyben et al., 2016) with four pretrained encoders, WavLM-base+ (Chen et al., 2022), XLS-R 300M (Babu et al., 2022), Whisper-small (Radford et al., 2023) and the emotion-specific emotion2vec-base (Ma et al., 2024b), under within-corpus, cross-corpus and leave-one-language-out (LOLO) protocols. All frozen encoders share one lightweight probe, so differences between them cannot be traced to the downstream head. Two of the encoders are additionally fine-tuned, with and without a domain-adversarial objective, and the two best frozen encoders are combined by late fusion. The analysis is organised around four research questions.

RQ1 asks whether same-language transfer is easier than cross-language transfer once the source and target corpora are matched. RQ2 asks which pretrained backbone generalises best under an identical probe, how reliable the ranking is, and whether an encoder pretrained specifically for emotion has an advantage over general-purpose ones. RQ3 asks how much of the cross-corpus gap can be closed without target labels, by label-free per-corpus standardisation, and whether costly fine-tuning, domain-adversarial training or fusion adds anything beyond that. RQ4 asks whether the acoustic cues that drive predictions, as measured by SHAP values on interpretable eGeMAPS descriptors, are shared across corpora and languages.

The main contributions are as follows. A matched design shows that same-language transfer offers no measurable advantage over cross-language transfer, which points to corpus effects as the dominant obstacle. Under an identical probe, Whisper-small outperforms WavLM-base+ on every corpus, whereas its advantage over XLS-R is concentrated in two English corpora and is not statistically reliable. The speech-emotion-specific emotion2vec-base does not generalise better than the general-purpose encoders. A strict versus corpus-standardised protocol quantifies how much of the gap label-free calibration closes, and fine-tuning, adversarial training and fusion are evaluated against that stronger baseline with a confirmatory statistical family that is kept deliberately small. Finally, a size-aware permutation analysis of SHAP importances shows that the apparent agreement between corpora at cue-group level is not distinguishable from chance. The remainder of the paper reviews related work (Section 2), describes the data and methods (Section 3), reports the results (Section 4), discusses implications and limitations (Section 5) and concludes (Section 6).

## 2. Related work

### *2.1. Benchmarks for cross-corpus and cross-lingual SER*

Cross-corpus SER has been studied since the early work on acoustic emotion recognition, which showed that classifiers trained on one corpus lose a large share of their accuracy on another and that normalisation strategies recover part of it (Schuller et al., 2010). The arrival of pretrained speech encoders changed the baseline but not the problem. Early studies showed that wav2vec 2.0 embeddings improve SER substantially over handcrafted features (Pepino et al., 2021), and the transformer era has been surveyed for dimensional and categorical emotion (Wagner et al., 2023). More recent benchmarks widen the scope. EmoBox standardises data splits for 32 datasets in 14 languages, compares ten pretrained models, and adds a cross-corpus test on four datasets with balanced test sets (Ma et al., 2024a). A second study combines 11 emotional speech datasets to compare evaluation protocols and examines Whisper for SER (Ibrahim et al., 2024). SER Evals concentrates on less common corpora, applies logit adjustment to account for differing class distributions, and reports that Whisper outperforms dedicated self-supervised models in cross-lingual settings (Osman et al., 2024).

Several studies address the language question directly. Han et al. (2024) combine layer-wise analysis with parameter-efficient fine-tuning in monolingual, cross-lingual and transfer settings and report that models with suitable knowledge transfer can approach the performance of native-speaker listeners. Upadhyay et al. (2024) observe that most work relies on the final transformer layer alone and propose a layer-anchoring strategy evaluated on an American English and a Taiwanese Mandarin podcast corpus. Phukan et al. (2025) question whether benchmark rankings are reliable when models pretrained for paralinguistic tasks are left out. None of these studies separates the language effect from the corpus effect with matched same-language and cross-language source–target pairs, and none reports strict and transductive results side by side.

### *2.2. Representations and layer-wise behaviour*

Self-supervised encoders such as WavLM (Chen et al., 2022) and the multilingual XLS-R (Babu et al., 2022) are pretrained on unlabeled speech, whereas Whisper is trained with large-scale weak supervision for recognition and translation (Radford et al., 2023). The SUPERB benchmark popularised the learnable weighted sum over layers as a light downstream head (Yang et al., 2021), which makes comparison between encoders cheap and controlled. Layer-wise analyses show that different layers encode different types of information (Pasad et al., 2021) and that speech foundation models retain surprisingly little of some non-verbal cues (Waheed et al., 2024). The emotion2vec model is pretrained on unlabeled emotion data by online distillation and reports consistent improvements across ten languages (Ma et al., 2024b). A mechanistic study of low-rank adaptation in the Whisper encoder examines how fine-tuning changes the contribution of individual layers to SER (Ma et al., 2025). These findings motivate the learned layer weighting used in the present study, whose behaviour is examined in Section 4.9.

### *2.3. Domain shift, calibration and adaptation*

Domain-adversarial training with a gradient reversal layer encourages representations that do not reveal the source domain (Ganin et al., 2016), and it has been transferred to SER with corpus or speaker identity as the nuisance variable. Recent work pursues robustness to unseen domains through embedding alignment for noise-robust and cross-corpus SER without fine-tuning or augmentation (Tiwari et al., 2025) and through an emotion-preserving conditional information bottleneck for domain-generalisable SER (Yuan et al., 2026). At test time, adaptation methods address shifts such as speaker variability and the difference between acted and naturalistic emotion (Dong et al., 2026). Per-corpus feature standardisation is the simplest member of this family because it uses only unlabeled target statistics, yet it is seldom reported separately from strict evaluation. Whether heavier machinery, such as fine-tuning or adversarial training, helps beyond this simple baseline is the question addressed in Section 4.6.

### *2.4. Explainability of emotion cues*

Handcrafted descriptors such as the eGeMAPS set remain attractive because each feature has a physical meaning (Eyben et al., 2016). SHAP values (Lundberg & Lee, 2017) have therefore been used to identify which prosodic and spectral cues drive SER decisions (Nfissi et al., 2024) and to relate deep embeddings to interpretable acoustic features through probing (Dixit et al., 2024). Recent explainable pipelines also attach SHAP to noise-robust architectures (Chakrabarty et al., 2025), and cue summaries derived from eGeMAPS have been used to ground audio language models in acoustic evidence (Tsangko et al., 2026). These analyses are typically carried out on one or two corpora. Whether the resulting cue rankings transfer across corpora and languages has received little attention, and the high correlation among eGeMAPS descriptors makes naive rank comparisons unreliable. The size-aware comparison in Section 4.11 addresses this point.

## 3. Materials and methods

### *3.1. Corpora*

Eight emotional speech corpora in five languages were used (Table 1). The English collection comprises CREMA-D (Cao et al., 2014), RAVDESS (Livingstone & Russo, 2018), SAVEE (Jackson & Haq, 2014) and TESS (Dupuis & Pichora-Fuller, 2010). The remaining corpora are EmoDB for German (Burkhardt et al., 2005), EMOVO for Italian (Costantini et al., 2014), ShEMO for Persian (Mohamad Nezami et al., 2019) and a corpus of Urdu speech (Latif et al., 2018). Only the four classes shared by all corpora were retained, namely angry, happy, neutral and sad, which left 11,284 clips before quality filtering and 11,282 after it. The corpora are strongly unbalanced in size. CREMA-D and ShEMO contribute 4,900 and 2,735 clips, whereas SAVEE, EMOVO and EmoDB contain only 300 to 339 clips each, and the four English corpora together account for 7,472 clips, about two thirds of the data. The number of speakers also differs by more than an order of magnitude, from two in TESS to 91 in CREMA-D. As a consequence, English acted speech dominates the training set of every non-English fold, and the English fold itself has the smallest training set (Section 3.3).

**Table 1.** Corpora used in the benchmark (four-class subset after quality filtering).

| Corpus | Language | Clips | Speakers | Characteristics |
| --- | --- | --- | --- | --- |
| CREMA-D | English | 4,900 | 91 | Crowd-rated actor portrayals of 12 sentences; many speakers, short clips |
| RAVDESS | English | 672 | 24 | Professional actors, two statements; long silences at clip edges |
| SAVEE | English | 300 | 4 | Four male speakers; phonetically balanced sentences |
| TESS | English | 1,600 | 2 | Two female speakers; target words in a carrier phrase |
| EmoDB | German | 339 | 10 | Studio recordings of actors; ten sentences |
| EMOVO | Italian | 336 | 6 | Six actors; fourteen sentences |
| ShEMO | Persian | 2,735 | 87 | Semi-natural excerpts from radio plays; strong class imbalance |
| URDU | Urdu | 400 | 29 | Talk-show excerpts; 100 clips per class; speaker identity confounded with emotion |

Clip and speaker counts refer to the four-class subset used here. Speaker identity in the URDU file names is confounded with emotion, because no speaker occurs in all four classes.

### *3.2. Preprocessing*

All audio was converted to 16 kHz mono, trimmed of leading and trailing silence (top_db = 30, with a 50 ms pad), centre-cropped to at most 10 s and scaled to an RMS level of −25 dBFS. Clips shorter than 0.5 s after processing were discarded, which removed two ShEMO clips. Trimming was introduced after a diagnostic showed that RAVDESS clips contain about 0.9 s of silence at each end, so that speech occupies only 49% of the signal, against 93–96% for CREMA-D, EmoDB, TESS and URDU. Trimming left the mean within-corpus UAR essentially unchanged (WavLM layer 5: 76.5% before, 76.4% after) but raised RAVDESS by 1.5 points and EMOVO by 3.8 points for that layer, and all reported results use the trimmed signals.

### *3.3. Evaluation protocols*

Three protocols were used. The within-corpus protocol applies speaker-grouped cross-validation to each corpus separately, with five folds where the number of speakers allows, four for SAVEE and two for TESS, and it provides the in-domain reference. The cross-corpus protocol trains on one corpus and tests on another, which yields 56 ordered source–target pairs. The leave-one-language-out (LOLO) protocol, illustrated in Fig. 1, holds out all corpora of one language and trains on the corpora of the other four languages, so that five folds result (German, Italian, Urdu, Persian and English). The English fold holds out four corpora at once and therefore trains on only 3,293 clips. In every case the headline measure is the unweighted average recall (UAR) of the four classes, computed separately for each held-out corpus and averaged over the eight corpora, so that large corpora do not dominate the average.

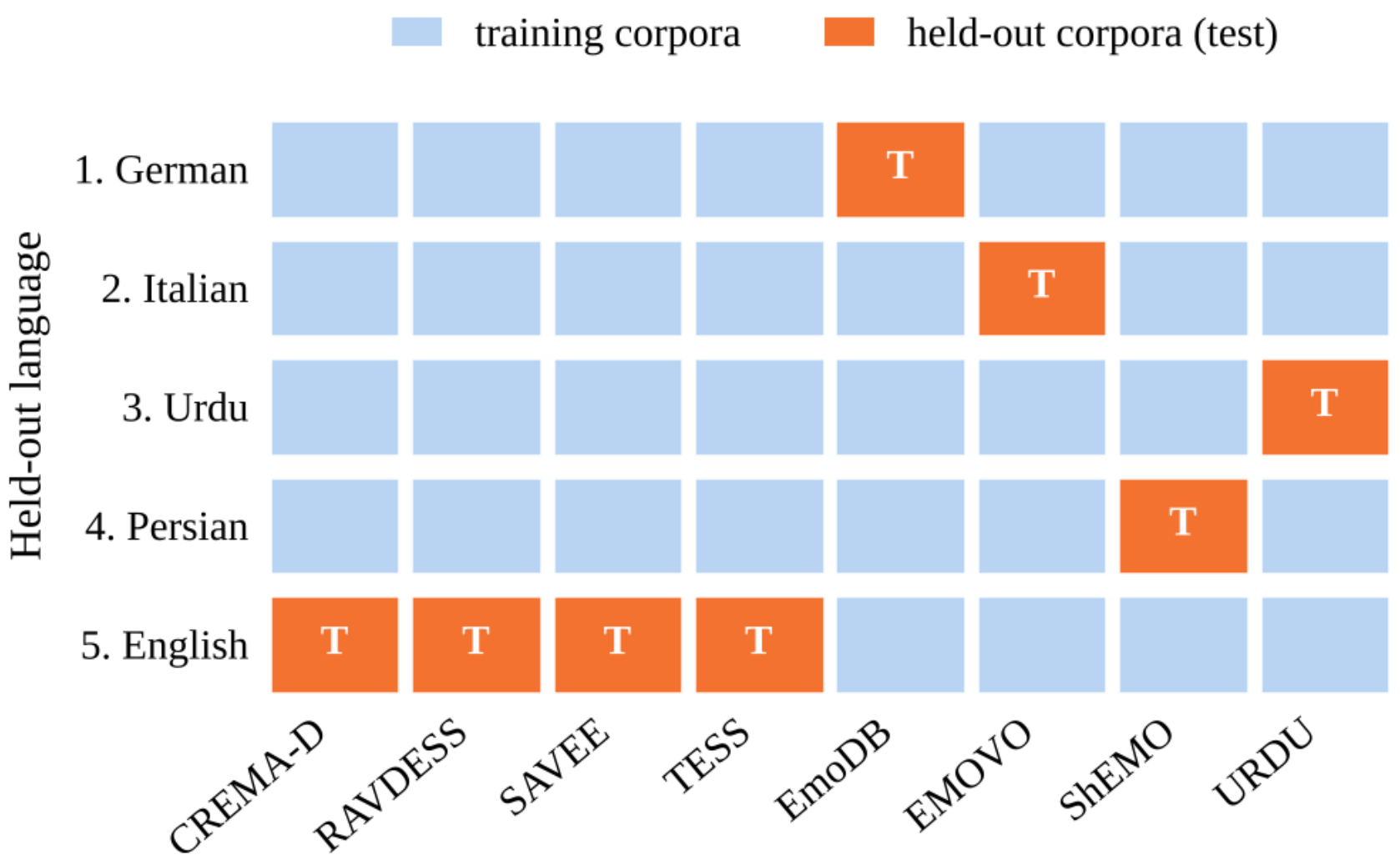

**Fig. 1.** Leave-one-language-out protocol. In each of the five folds, all corpora of one language are held out (T) and the corpora of the remaining four languages form the training set. The English fold contains four held-out corpora and the smallest training set.

Each protocol was evaluated in two modes. Under the strict mode, no information from the target corpus is used at any stage of training or inference. Under the corpus-z mode, the features of each corpus are standardised with the statistics of that corpus, as in Eq. (1), whereas training features are standardised with training statistics:

$$z = (x - \mu_c) / (\sigma_c + \varepsilon) \tag{1}$$

Here $x$ is a feature vector, $\mu_c$ and $\sigma_c$ are the per-dimension mean and standard deviation of corpus $c$, and $\varepsilon$ is a small constant. The operation needs a sample of unlabeled target recordings and is therefore transductive. Its effect is reported separately from the strict results throughout the paper and is never mixed with them. The UAR over $C = 4$ classes is defined in Eq. (2), where $\mathrm{TP}_c$ and $\mathrm{FN}_c$ are the true positives and false negatives of class $c$, and the chance level is 25%:

$$\mathrm{UAR} = (1/C)\, \Sigma_c\, \mathrm{TP}_c / (\mathrm{TP}_c + \mathrm{FN}_c) \tag{2}$$

### *3.4. Handcrafted baselines and base classifiers*

Handcrafted features were the 88 eGeMAPS v02 functionals extracted with openSMILE. They were classified with four standard learners: a radial-basis support vector machine (SVM, $C = 1$), a random forest (RF, 300 trees), gradient-boosted trees (XGB) and a multilayer perceptron (MLP), all with class-balanced weighting where the implementation allows it. Frozen WavLM-base+ embeddings, obtained by mean pooling the hidden states over time, were fed to the same four learners. A layer sweep over the 13 hidden-state layers used logistic regression ($C = 0.1$) and within-corpus data only, so that the layer choice (layer 6) never saw cross-corpus or held-out information. Cross-corpus and LOLO runs balanced the training set to 200 clips per corpus–class pair per epoch.

### *3.5. Frozen foundation encoders and a common probe*

Four frozen backbones were compared: WavLM-base+ (about 95 M parameters), XLS-R 300M, the encoder of Whisper-small (about 88 M parameters) and emotion2vec-base (Ma et al., 2024b). The last is a base-sized transformer pretrained on unlabeled emotional speech by self-distillation, and it was included as a representative of encoders designed for emotion. The pretrained-only checkpoint was used, not the variant that was further fine-tuned on emotion labels, so that no emotion supervision on the evaluated corpora can leak into the representation. The hidden states of every layer were mean-pooled over time and cached, giving 13 layers for WavLM-base+ and Whisper-small, 25 layers for XLS-R and 9 layers for emotion2vec-base (the output of the modality encoder and the eight transformer blocks, 768 dimensions each). The emotion2vec features were extracted with the FunASR toolkit, and the extra utterance-level tokens that the model prepends were removed before pooling. An identical probe was trained on each backbone. Following the weighted-sum idea of SUPERB (Yang et al., 2021), the probe learns a softmax weighting over layers, normalises the weighted sum and passes it through a small multilayer perceptron, as in Eqs. (3) and (4):

$$h = \mathrm{LN}(\Sigma_l\, \alpha_l x_l), \quad \alpha = \mathrm{softmax}(a) \tag{3}$$

$$p(y \mid h) = \mathrm{softmax}(W_2\, \mathrm{Dropout}(\mathrm{GELU}(W_1 h))) \tag{4}$$

In these equations $x_l$ is the pooled representation of layer $l$, $a$ holds the learnable layer logits, LN denotes layer normalisation, and $W_1$ and $W_2$ are the weights of the hidden and output layers. Table 2 lists the full configuration. Epochs were balanced across corpus–class pairs, so that the large English corpora did not swamp the small ones, and a speaker-disjoint validation split drawn from the training corpora selected the checkpoint with the highest validation UAR. Every probe configuration was run with three seeds.

**Table 2.** Configuration of the probe and of the fine-tuned models.

| Setting (probe) | Value | Setting (fine-tuning) | Value |
| --- | --- | --- | --- |
| Pooling | mean over time | Epochs | 5 |
| Layer weights | softmax, all layers | Encoder learning rate | $2 \times 10^{-5}$ |
| Hidden units / dropout | 256 / 0.3 | Head learning rate | $3 \times 10^{-4}$ |
| Epochs | 25 | Weight decay / warm-up | $10^{-2}$ / 10% |
| Optimiser | AdamW (Loshchilov & Hutter, 2019) | Head dropout / clipping | 0.2 / 1.0 |
| Learning rate / decay | $10^{-3}$ / cosine | Input | clips up to 10 s, per-clip z-norm |
| Weight decay | $10^{-2}$ | Adversarial weight (max) | 0.1 (DANN ramp) |
| Batch size | 64 | Batch size | 8 × 2 accumulation |
| Epoch sampling | 200 per corpus–class | Epoch sampling | 200 per corpus–class |
| Validation | 10% of speakers | Validation | 10% of speakers |

### *3.6. Fine-tuning and domain-adversarial training*

XLS-R 300M (denoted M2) and WavLM-base+ (M3) were fine-tuned end to end in strict mode, with the convolutional feature encoder frozen mixed-precision training and a head that follows the probe (layer-weighted mean pooling, normalisation and a 256-unit hidden layer, with dropout 0.2). The domain classifier has a 128-unit hidden layer and a learning rate of $10^{-3}$. Hyperparameters were fixed in advance and never tuned on held-out languages (Table 2). Fine-tuning was repeated with a domain-adversarial branch, in which a corpus classifier is attached to the pooled representation through a gradient reversal layer (Ganin et al., 2016). The joint objective in Eq. (5) minimises the emotion loss and, through the reversed gradient, maximises the confusion of the corpus classifier:

$$\mathscr{L} = \mathscr{L}_{\mathrm{emo}}(\theta_f, \theta_e) + \mathscr{L}_{\mathrm{dom}}(\theta_f, \theta_d) \quad \text{with} \quad \partial \mathscr{L}_{\mathrm{dom}}/\partial \theta_f \leftarrow -\lambda\, \partial \mathscr{L}_{\mathrm{dom}}/\partial \theta_f \tag{5}$$

Here $\theta_f$ are the shared encoder parameters, $\theta_e$ and $\theta_d$ are the emotion and domain heads, and the coefficient $\lambda$ follows the standard domain-adversarial schedule, $\lambda = 0.1\,(2 / (1 + e^{(-10p)}) - 1)$, where $p$ is the fraction of training steps completed. The domain labels are the training corpora. Each fine-tuned configuration was run with three seeds. A consistent protocol across seeds matters here because fine-tuned results turned out to be sensitive to the seed (Section 4.6). For that reason, the first seed of both models was rerun under exactly the settings of the other two seeds before any comparison was made.

### ***3.7. Late fusion***

The two strongest frozen backbones, Whisper-small and XLS-R, were combined by averaging the class posteriors of their probes, as in Eq. (6), with no additional parameters:

$$p_{\text{fusion}}(y \mid x) = ½\,[p_W(y \mid x) + p_X(y \mid x)] \tag{6}$$

where $p_{\text{W}}$ and $p_{\text{X}}$ are the Whisper and XLS-R probe posteriors. The fusion experiment was run as an independent set of seeds with its own single-backbone baselines, which therefore differ slightly from the main runs. It is regarded as exploratory and is compared only with its own baselines.

### ***3.8. Cue importance and agreement analysis***

For the explainability analysis, an XGB classifier was trained on the eGeMAPS features of each corpus with speaker-grouped folds, and TreeSHAP values (Lundberg & Lee, 2017) were computed on the held-out folds. The importance of a cue is its mean absolute SHAP value, expressed as a share of the total, and its direction is the sign of the Spearman correlation between the feature value and the SHAP value. The 88 descriptors were assigned to seven acoustic groups (pitch, loudness and energy, rhythm and timing, formants, spectral balance, spectral shape and voice quality). Agreement between corpora was measured by the mean Spearman correlation of importance profiles over the 28 corpus pairs, with the agreement between folds of the same corpus as an upper reference. Because eGeMAPS descriptors are strongly correlated, agreement was also evaluated for 15 clusters obtained by complete-linkage clustering on the absolute Spearman correlation, and for the seven groups. A size-aware permutation baseline (3,000 random partitions with the same unit sizes) separates genuine agreement from the effect of unit size.

### ***3.9. Statistical analysis***

Differences between systems were tested on the eight per-corpus UAR values, averaged over seeds, because the corpus is the unit of generalisation. The test is an exact two-sided Wilcoxon signed-rank test (Wilcoxon, 1945); with $n = 8$ the smallest attainable p-value is 0.0078. Confidence intervals for mean differences are percentile intervals from 10,000 bootstrap resamples of the corpora. The confirmatory family was restricted to three comparisons that address the research questions directly (Whisper against WavLM, Whisper against a fine-tuned model, and corpus-z against strict evaluation for Whisper), and Holm correction (Holm, 1979) was applied over this family, as in Eq. (7), where $p_{(1)} \leq \ldots \leq p_{(\text{m})}$ are the ordered raw p-values:

$$p_{(i)\text{Holm}} = \max_{j \leq i} \min\{1, (m - j + 1)\, p_{(j)}\} \tag{7}$$

Every other comparison is labelled exploratory and reported with its unadjusted p-value. The comparisons that involve emotion2vec-base were added after the main analysis and are exploratory; for them, a Holm correction over the five emotion2vec contrasts of Table 8 is additionally quoted in the text. The family was fixed after the results had first been inspected, which is acknowledged as a limitation in Section 5.3. For the 56 source–target pairs of the base experiments, paired Wilcoxon tests were also computed, but because pairs share corpora, their p-values are optimistic and the median difference and the number of wins are reported first.

### *3.10. Implementation*

All experiments ran on a single NVIDIA Tesla T4 GPU in Google Colab with PyTorch, Hugging Face Transformers, scikit-learn, XGBoost, openSMILE and SHAP. A probe run over five LOLO folds took 60–95 s once the features were cached, whereas one seed of fine-tuning took about 82 min for WavLM-base+ and 152 min for XLS-R 300M. Extracting the 13 layers of the Whisper-small encoder for all clips took 13.2 min, and extracting the 9 layers of emotion2vec-base took 8.2 min. Random seeds, split definitions and all intermediate result tables are part of the released package (see Data availability).

## 4. Results

### *4.1. Within-corpus baselines and layer choice*

Table 3 summarizes the layer sweep on trimmed features, which used speaker-grouped cross-validation inside each corpus. The mean UAR rose from 60.9% at the input embedding to a plateau of 76.4–76.8% at layers 5 to 8 and declined to 70.7% at the last layer. Layer 6 was best (76.8%) and was therefore fixed for all later WavLM experiments with the classical learners, which is a choice made from in-domain data only. The two eGeMAPS classifiers reached 60.7% (logistic regression) and 57.9% (SVM), so that the best intermediate layer exceeded the handcrafted baseline by about 16 points even before any cross-corpus shift is introduced.

**Table 3.** Mean within-corpus UAR (%) over eight corpora by WavLM-base+ layer (logistic regression) and for eGeMAPS.

| Layer | UAR | Layer | UAR | Layer | UAR | Layer / feature |
| --- | --- | --- | --- | --- | --- | --- |
| 0 | 60.9 | 4 | 75.4 | 8 | 76.4 | 12: 70.7 |
| 1 | 69.1 | 5 | 76.4 | 9 | 75.2 | eGeMAPS-LR: 60.7 |
| 2 | 70.4 | 6 | 76.8 | 10 | 74.2 | eGeMAPS-SVM: 57.9 |
| 3 | 73.0 | 7 | 76.7 | 11 | 72.8 | chance: 25.0 |

Layer 6 gave the highest mean (76.8%) and was fixed before any cross-corpus experiment.

Table 4 compares the four classical learners across all protocols. Within a corpus, the WavLM layer-6 features reached 66.8–77.9% UAR, against 56.3–60.9% for eGeMAPS. The advantage of the learned representation is not uniform across classifiers: the random forest was the weakest learner on WavLM features (66.8%), whereas it was among the strongest on eGeMAPS (60.8%), which suggests that axis-aligned splits suit the low-dimensional handcrafted descriptors better than the 768-dimensional embeddings.

**Table 4.** Mean UAR (%) of the classical learners under each protocol (WavLM-base+ layer 6 and eGeMAPS).

| Features | Learner | Within-corpus | Cross, strict | Cross, corpus-z | LOLO, strict | LOLO, corpus-z |
| --- | --- | --- | --- | --- | --- | --- |
| WavLM-L6 | SVM | 77.9 | 43.9 | 62.4 | 57.7 | 74.3 |
| WavLM-L6 | RF | 66.8 | 44.9 | 56.8 | 54.9 | 71.0 |
| WavLM-L6 | XGB | 72.2 | 47.6 | 58.0 | 59.3 | 72.4 |
| WavLM-L6 | MLP | 74.9 | 49.3 | 61.5 | 60.5 | 71.9 |
| eGeMAPS | SVM | 57.9 | 36.8 | 49.3 | 48.9 | 57.7 |
| eGeMAPS | RF | 60.8 | 39.9 | 46.8 | 50.6 | 55.9 |
| eGeMAPS | XGB | 60.9 | 40.6 | 47.2 | 51.8 | 55.5 |
| eGeMAPS | MLP | 56.3 | 40.5 | 48.2 | 50.3 | 55.6 |

Cross-corpus values are means over the 56 ordered source–target pairs; LOLO values are means over the eight held-out corpora (one seed). Chance is 25%.

### *4.2. Cross-corpus transfer*

Moving from within-corpus to strict cross-corpus evaluation cost between 20 and 34 points for WavLM layer 6, depending on the learner. The SVM lost the most (77.9% to 43.9%, a drop of 34.0 points), and the MLP lost 25.6 points (74.9% to 49.3%). Handcrafted features fell from 56.3–60.9% to 36.8–40.6%, a smaller absolute loss because they started lower. Bootstrap intervals over the eight target corpora confirm that the intervals of the two feature types do not overlap in strict mode (for the SVM, WavLM 43.9% [95% CI 39.5, 48.7] against eGeMAPS 36.8% [34.6, 39.4]). Paired tests over the 56 source–target pairs agree: WavLM layer 6 exceeded eGeMAPS by a median of 6.5 points in strict mode (41 of 56 pairs; Holm-corrected $p < 0.001$) and by 14.3 points after corpus-wise standardisation (54 of 56 pairs). Because pairs share corpora, these p-values are optimistic, and the median differences and win counts carry the argument.

Fig. 2 shows the full source–target matrices. Transfer was strongly asymmetric. Models trained on EmoDB generalised best (a row mean of 60.4% for the WavLM SVM in strict mode), whereas models trained on RAVDESS and SAVEE averaged only 32.9% and 32.7%. In the handcrafted setting, SAVEE as a source fell to 26.0%, essentially chance. These weak sources are the corpora with few speakers (SAVEE has four), long silences (RAVDESS) or a single elicitation style, which indicates that the diversity of the source matters as much as its size. Near-constant predictions occurred in 5 of the 56 strict pairs for WavLM layer 6 and in 10 of the 56 for eGeMAPS, but in none under corpus-z. Corpus-wise standardisation lifted the mean WavLM UAR from 43.9–49.3% to 56.8–62.4% and therefore removed most collapsed cells, a first indication that much of the strict-mode failure reflects feature offsets between corpora.

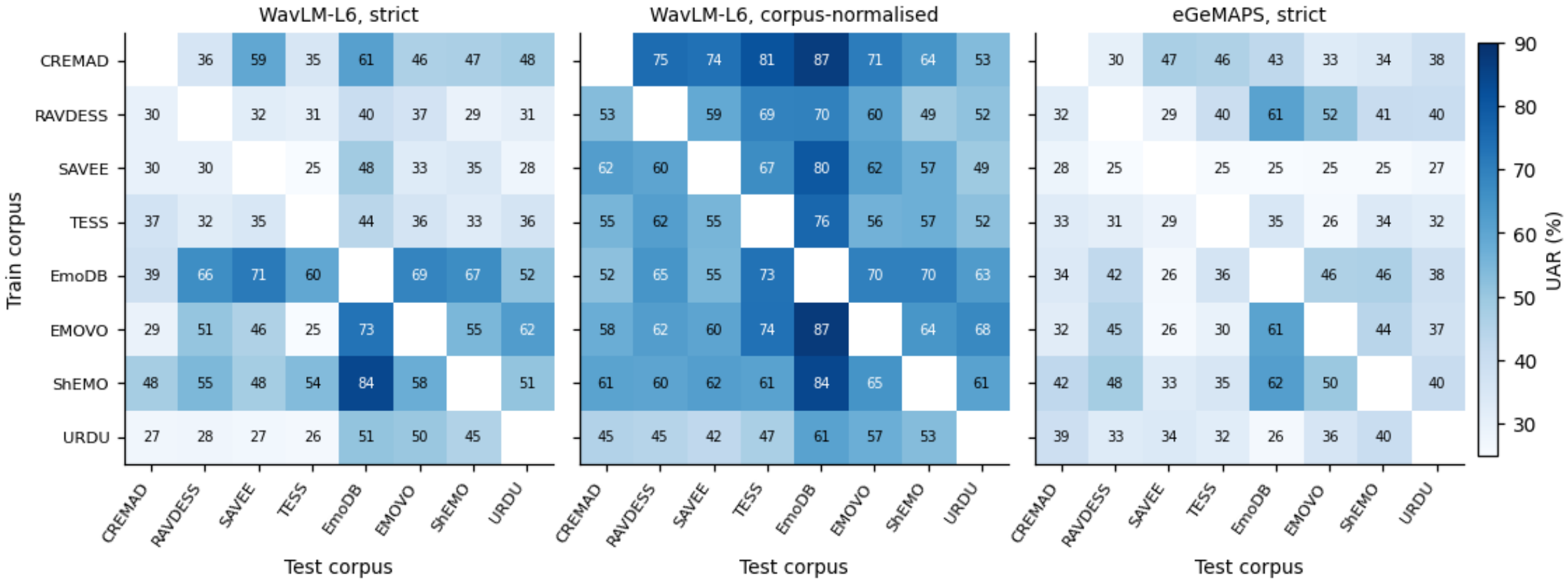

**Fig. 2.** Cross-corpus UAR (%) with the SVM. Rows are training corpora and columns are test corpora. Left: WavLM layer 6, strict. Centre: WavLM layer 6 after per-corpus standardisation. Right: eGeMAPS, strict.

### *4.3. Language versus corpus (RQ1)*

The matched analysis in Table 5 addresses the first research question. For each English target corpus, the mean UAR obtained from the other English corpora was compared with the mean UAR obtained from non-English corpora, so that the target is held constant. If language mismatch were the main obstacle, English sources should outperform non-English sources for English targets. The differences were small and of inconsistent sign: +3.9 points for WavLM layer 6 after standardisation and −2.7 points in strict mode, with similar magnitudes for eGeMAPS. None was significant, and the Holm-corrected p-values were 0.81–0.89. The earlier comparison of all same-language and different-language pairs points in the same direction. For the SVM on WavLM layer 6 in strict mode, same-language pairs averaged 34.3% and different-language pairs 46.6%, so same-language transfer was, if anything, worse. A same-language source is evidently not a safer choice than a foreign one, mostly because the English corpora differ from one another as much as they differ from German or Persian speech.

**Table 5.** Matched comparison for English targets: other-English sources minus non-English sources (UAR points).

| Features | Mode | Mean difference | p (unadjusted) | p (Holm) |
| --- | --- | --- | --- | --- |
| WavLM layer 6 | corpus-z | +3.9 | 0.203 | 0.81 |
| WavLM layer 6 | strict | −2.7 | 0.445 | 0.89 |
| eGeMAPS | corpus-z | −1.7 | 0.479 | 0.89 |
| eGeMAPS | strict | −2.8 | 0.236 | 0.81 |

Each test compares four English target corpora (CREMA-D, RAVDESS, SAVEE and TESS). Positive values mean that English sources transfer better to English targets. Classifier results are averaged over the four learners; Holm correction covers the four tests.

### *4.4. Multi-language training*

Training on four languages at once, as in the LOLO protocol, helped on average but not uniformly (Fig. 3). Compared with a model trained on a single other-language corpus, the LOLO model gained 8.9–11.9 points in strict mode and 12.0–14.8 points after standardisation for WavLM layer 6, across the four learners. In a paired test over the eight target corpora, the gain over the mean single source was positive for all eight targets, in strict mode (median +11.3 points) and after standardisation (median +13.9 points), with a Holm-corrected p-value of 0.031 in both cases, the smallest value attainable with eight corpora after correction for four comparisons. Compared with the best single source, which is an oracle that cannot be identified in advance, the picture changed. In strict mode, multi-language training was 3.4 points worse on average (better for only 3 of 8 targets, Holm $p = 0.77$), and after standardisation it was 5.0 points better (7 of 8 targets, Holm $p = 0.062$). The result is clearest for CREMA-D, where the LOLO model (38.5%) did no better than the mean single source (38.2%) and fell 11.8 points below the best source (50.3%), whereas EmoDB gained 30.8 points over the mean single source (91.5% against 60.7%). Pooling languages is therefore a robust way to avoid a poor source, but it does not substitute for a well-matched one, and the English fold is hardest because all four English corpora are removed at once and only 3,293 clips remain.

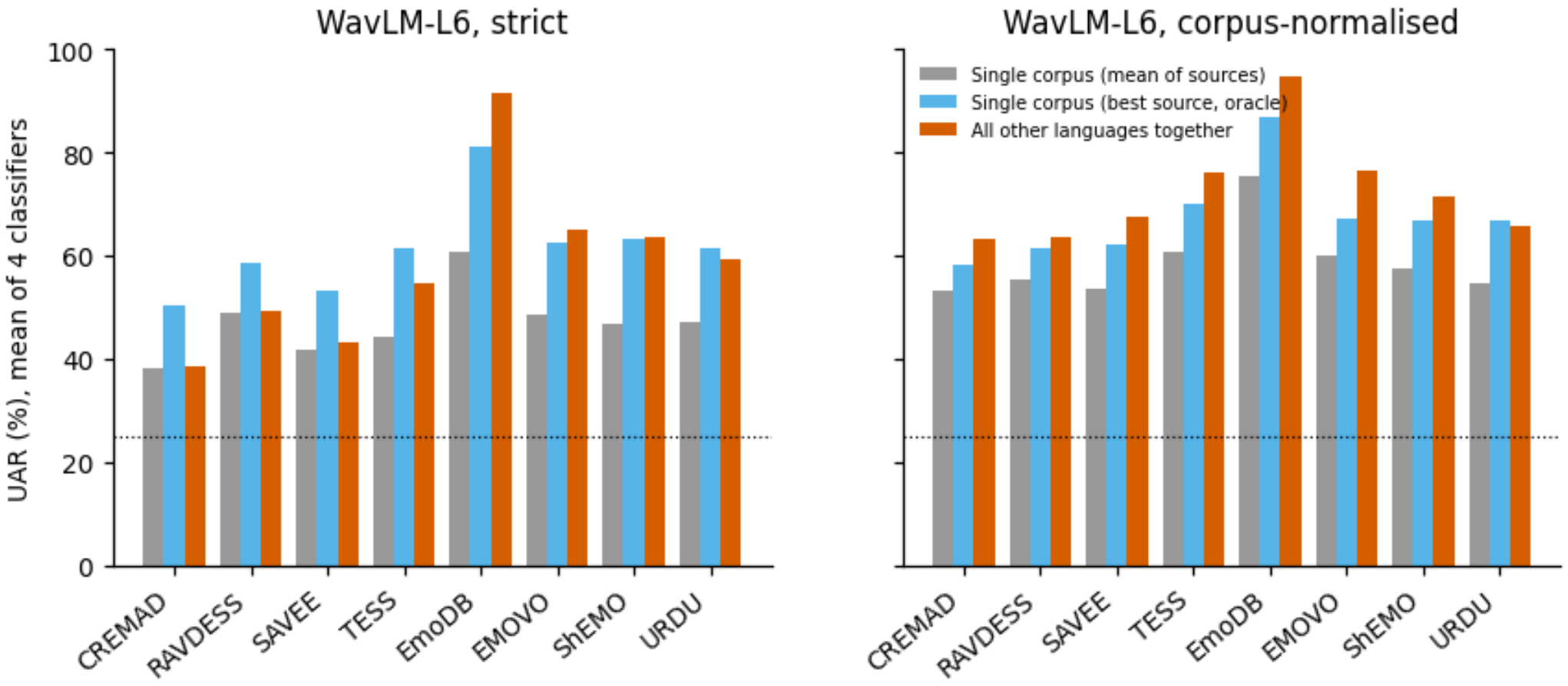

**Fig. 3.** UAR (%) per target corpus for WavLM layer 6 (mean of four learners): the mean single source, the best single source (oracle) and all other languages together (LOLO). Left: strict. Right: after per-corpus standardisation.

### *4.5. Frozen foundation backbones under an identical probe (RQ2)*

Table 6 summarises the four frozen backbones under LOLO with the common probe. In strict mode, Whisper-small reached 70.05% UAR, followed by XLS-R (66.42%), WavLM-base+ (62.30%) and the emotion-specific emotion2vec-base (59.38%). Seed standard deviations stayed below 0.5 points for the probes, so the ordering is not a seed artefact. Whisper outperformed WavLM-base+ on all eight corpora (Table 7), with the largest margins on CREMA-D (60.3% against 41.1%) and RAVDESS (69.6% against 56.7%) and the smallest on SAVEE (58.5% against 57.6%). The mean difference of +7.7 points (95% CI 4.4–11.8) remains significant after Holm correction (Table 8, C1).

**Table 6.** Eight-corpus mean UAR (%) of all systems under LOLO (mean ± SD over three seeds).

| System | Strict | Corpus-z | Gain from corpus-z |
| --- | --- | --- | --- |
| WavLM-base+ probe | 62.30 ± 0.33 | 70.36 ± 0.39 | +8.1 |
| XLS-R 300M probe | 66.42 ± 0.38 | 75.18 ± 1.05 | +8.8 |
| Whisper-small probe | 70.05 ± 0.44 | 74.88 ± 0.70 | +4.8 |
| emotion2vec-base probe | 59.38 ± 0.72 | 69.72 ± 0.67 | +10.3 |
| XLS-R 300M fine-tuned | 63.18 ± 2.17 | not run | – |
| WavLM-base+ fine-tuned | 62.26 ± 3.03 | not run | – |
| Fusion run: Whisper probe | 71.18 ± 0.69 | 75.59 ± 0.52 | +4.4 |
| Fusion run: XLS-R probe | 64.65 ± 0.66 | 75.48 ± 0.88 | +10.8 |
| Fusion run: Whisper + XLS-R | 69.99 ± 0.81 | 77.30 ± 0.38 | +7.3 |

Fine-tuned models used strict evaluation only, with the adversarial weight set to 0.1. The three fusion-run rows come from an independent set of seeds with their own single-backbone baselines and should be compared with each other, not with the upper rows.

The comparison with XLS-R is less clear-cut. Whisper led by 3.6 points (95% CI −2.2 to 10.0; unadjusted $p = 0.46$, Table 8, E1), and the lead came almost entirely from two English corpora, CREMA-D (+15.5) and TESS (+19.3). On the remaining six corpora the mean difference was −1.0 points, and XLS-R was the strongest backbone on EMOVO (77.0% against 67.8%), SAVEE and URDU. The data therefore support a narrower statement than a general advantage: Whisper was more robust than XLS-R on English acted corpora when no calibration was applied, and the two were statistically indistinguishable overall. EmoDB was close to ceiling for every backbone (89.8–96.1%), which limits its power to separate them. These observations agree with the report that Whisper outperforms self-supervised models in cross-lingual SER (Osman et al., 2024), and they add that the margin depends strongly on the corpus. The held-out language also matters. For the Whisper probe, the four English corpora averaged 65.6% UAR in strict mode against 74.6% for the four non-English corpora, a gap that is consistent with the smaller training set of the English fold.

The speech-emotion-specific encoder did not generalise better than the general-purpose ones. In strict mode, emotion2vec-base was 10.7 points below Whisper (95% CI −14.8 to −6.7; lower on all eight corpora; Table 8, E6), which remains significant after correction over the exploratory emotion2vec contrasts (adjusted $p = 0.039$), and it was 7.0 points below XLS-R (E7; adjusted $p = 0.117$). Its difference from WavLM-base+ (−2.9 points, 95% CI −7.5 to 1.2; E8) was not significant. The deficit was concentrated in the English corpora, where the strict mean was 49.5% against 55.2% for WavLM-base+, 57.1% for XLS-R and 65.6% for Whisper, while on the four non-English corpora it reached 69.2%, close to WavLM-base+ (69.4%). CREMA-D was the only corpus on which it exceeded both WavLM-base+ and XLS-R (46.9% against 41.1% and 44.8%). Label-free standardisation helped this encoder the most (+10.3 points; 95% CI 5.7–14.5; all eight corpora; E9), which brought it to 69.7% and to the level of WavLM-base+ (70.4%), but still 5.2 points below Whisper (lower on all eight corpora) and 5.5 points below XLS-R. A plausible reason is that its pretraining data and objective tie the representation to the recording conditions of the emotional corpora seen in pretraining, so corpus offsets remain large when the target corpus differs, but this explanation was not tested.

**Table 7.** Strict LOLO UAR (%) per held-out corpus (mean of three seeds).

| Corpus | WavLM probe | XLS-R probe | Whisper probe | emotion2vec probe | XLS-R fine-tuned | WavLM fine-tuned | Fusion run |
| --- | --- | --- | --- | --- | --- | --- | --- |
| CREMA-D | 41.06 | 44.79 | 60.26 | 46.86 | 57.32 | 37.95 | 51.07 |
| RAVDESS | 56.68 | 67.23 | 69.62 | 53.78 | 59.16 | 62.59 | 67.23 |
| SAVEE | 57.57 | 61.67 | 58.54 | 43.96 | 46.67 | 49.65 | 61.25 |
| TESS | 65.52 | 54.52 | 73.79 | 53.48 | 48.90 | 58.33 | 71.90 |
| EmoDB | 89.80 | 93.50 | 96.11 | 89.02 | 97.45 | 93.72 | 99.09 |
| EMOVO | 62.30 | 76.98 | 67.76 | 59.82 | 59.42 | 68.15 | 70.93 |
| ShEMO | 67.50 | 68.76 | 71.52 | 67.76 | 76.19 | 69.86 | 71.14 |
| URDU | 58.00 | 63.92 | 62.83 | 60.33 | 60.33 | 57.83 | 67.33 |
| **Mean** | **62.30** | **66.42** | **70.05** | **59.38** | **63.18** | **62.26** | **69.99** |

The fusion column belongs to the independent fusion run (Whisper + XLS-R) and is reported for completeness. EmoDB is close to ceiling for every system, whereas CREMA-D and TESS separate the systems most.

### *4.6. Fine-tuning and adversarial training (RQ3)*

Fine-tuning did not improve on the frozen probes (Table 6). Fine-tuned XLS-R reached $63.18 \pm 2.17\%$ and fine-tuned WavLM-base+ $62.26 \pm 3.03\%$. The first is 3.2 points below the frozen XLS-R probe (exploratory $p = 0.46$) and the second is indistinguishable from the frozen WavLM probe (+0.04 points, $p = 0.95$). Against the best frozen system, Whisper outperformed fine-tuned XLS-R by 6.9 points (95% CI 1.3–13.2; six of eight corpora; unadjusted $p = 0.078$, Holm-adjusted $p = 0.109$) and fine-tuned WavLM by 7.8 points (95% CI 3.2–13.1; seven of eight corpora; unadjusted $p = 0.016$, exploratory). The first comparison belongs to the confirmatory family and does not remain significant after correction, so the data support the statement that fine-tuning does not help, but they do not establish that frozen probes are better. Fine-tuned models were also less stable: the strict LOLO UAR of XLS-R across the three seeds was 60.70%, 64.73% and 64.12%, and that of WavLM-base+ was 65.64%, 61.39% and 59.76%, a spread of 4.0 to 5.9 points against less than 1 point for the probes. On individual corpora, fine-tuning helped where the source mixture happened to match the target (XLS-R on ShEMO, 76.2% against 68.8% for the probe, and on EmoDB, 97.5%) and hurt on the English corpora with few speakers, such as TESS (48.9% against 54.5%) and SAVEE (46.7% against 61.7%).

The domain-adversarial objective had no measurable effect in strict mode. With the weight set to 0.1, the eight-corpus UAR of the first-generation WavLM probe changed from 61.18% to 61.06%, that of the Whisper probe from 70.05% to 70.09%, and, after standardisation, the WavLM probe even decreased from 71.00% to 69.99%. An early comparison for fine-tuned XLS-R had suggested a gain of 5.4 points from the adversarial branch, but this difference vanished once all seeds were rerun under an identical protocol, and it is therefore attributed to protocol and seed differences instead of to the objective. The negative result is plausible in hindsight. Corpus identity is strongly encoded in the lowest layers, and a reversed gradient on the pooled representation does not remove offsets that standardisation of the input features removes directly, as Section 4.7 shows.

### ***4.7. Label-free calibration and late fusion (RQ3)***

Per-corpus standardisation improved every frozen backbone (Table 6), by 8.1 points for WavLM-base+, 8.8 for XLS-R, 4.8 for Whisper and 10.3 for emotion2vec-base. As a consequence, calibrated WavLM (70.36%) matched uncalibrated Whisper (70.05%), so label-free calibration alone closed a gap of the same size as the one produced by the change of backbone. The gap between the backbones also narrowed once calibration was applied. The spread between the best and the worst backbone fell from 10.7 points in strict mode to 5.5 points under corpus-z, and XLS-R (75.18%) and Whisper (74.88%) were indistinguishable within seed variation, so the strict-mode ranking of the two did not carry over. For Whisper, the calibration gain was positive on six of eight corpora (95% CI 1.1–8.6) but did not survive Holm correction (Table 8, C3; adjusted $p = 0.109$). It is therefore reported as a consistent trend, not as a confirmed effect. The smaller gain for Whisper is itself informative, because it suggests that the weakly supervised encoder is already more invariant to corpus offsets than the self-supervised ones.

Late fusion of the Whisper and XLS-R probes was evaluated in an independent run with its own baselines (Table 6, last three rows). In strict mode, the fusion reached $69.99 \pm 0.81$%, which is 5.3 points above its XLS-R baseline (64.65%) but 1.2 points below its Whisper baseline (71.18%), so fusion offered no benefit over the stronger single model when no calibration was applied. After standardisation, the fusion reached $77.30 \pm 0.38$%, which is 1.7 and 1.8 points above the two baselines (75.59% and 75.48%) and the highest value observed in this study. The gain is modest and was not tested for significance, but it is consistent with the finding of Section 4.5 that the two backbones err on different corpora, so their posteriors complement each other once offsets have been removed. Fusion also reached the highest strict UAR on EmoDB (99.09%) and URDU (67.33%) in Table 7.

### ***4.8. Error analysis***

Fig. 4 shows which classes drive the differences between systems. Happy speech separated the systems most clearly: its recall was 67.2% for the Whisper probe against 25.7% for the emotion2vec probe, 30.4% for fine-tuned XLS-R and 34.1% for fine-tuned WavLM-base+, so the margin of Whisper on happy speech is the main reason for its advantage. The other systems failed in different directions. Fine-tuned WavLM-base+ drifted towards sad (51.0% of happy and 62.4% of neutral clips were labelled sad, giving a sad recall of 87.9% at a precision of only 38.8%), whereas fine-tuned XLS-R drifted towards neutral (43.4% of happy clips were labelled neutral, and the neutral recall of 71.3% came with a precision of 46.3%). The emotion2vec probe spread happy clips almost evenly over the other three classes (21.1–26.9% each) and labelled 32.0% of neutral clips as sad. The Whisper probe distributed its errors most evenly, with every class above 44% recall, and its main confusion was neutral speech labelled as sad (43.5%). Precision was highest for angry speech in all four systems (70.7–88.8%) and lowest for sad speech in the Whisper probe (51.1%) and fine-tuned WavLM-base+ (38.8%), for neutral speech in fine-tuned XLS-R (46.3%) and for happy speech in the emotion2vec probe (44.6%); these values are pooled over all clips, use one seed for the probes and three pooled seeds for the fine-tuned models. Neutral speech was hard for most systems, probably because neutral recordings lie between low-arousal sad and moderately aroused happy speech in the acoustic space, and the corpora differ in what counts as neutral.

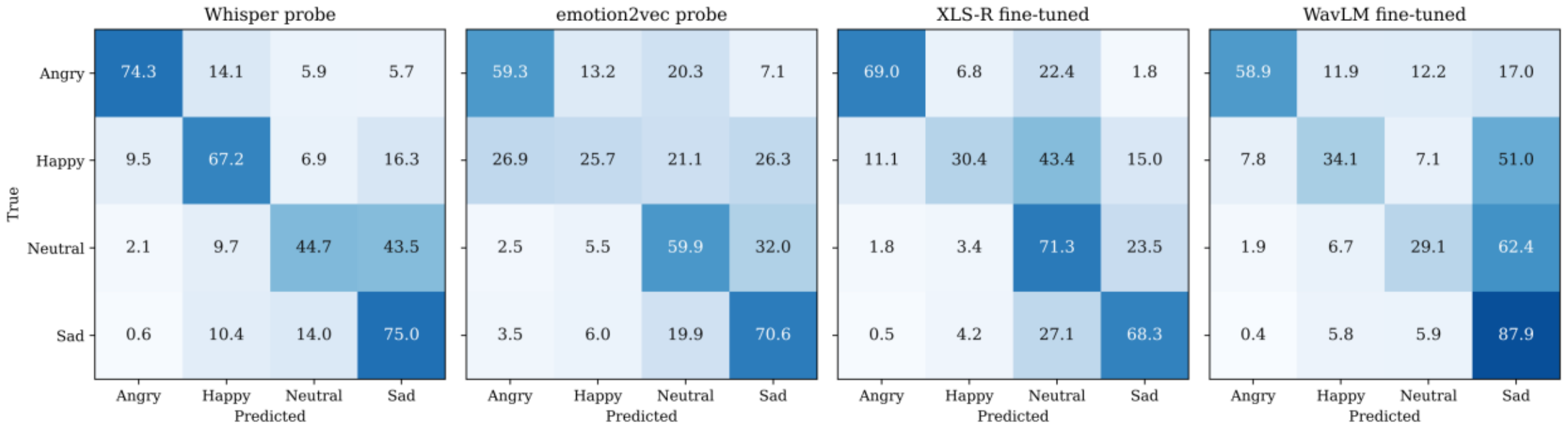

**Fig. 4.** Row-normalised confusion matrices (%) under strict LOLO for the Whisper-small probe, the emotion2vec-base probe, fine-tuned XLS-R and fine-tuned WavLM-base+. Rows are true classes and columns are predicted classes; the diagonal gives the recall of each class.

### *4.9. Learned layer weights*

The learned layer weights (Fig. 5) show where the emotional information of Whisper concentrates. The weights peaked at layers 5 and 6 (0.102 and 0.100, against a uniform $1/13 \approx 0.077$) and declined towards both the lowest and the highest layers, which received 0.063–0.066. The first-generation WavLM probe peaked at a similar depth (layer 5, weight 0.112), whereas the XLS-R weights were almost flat (0.033–0.049 against a uniform 0.04). Mid-depth layers therefore carry most of the emotion-relevant information for Whisper and WavLM, in line with the within-corpus layer sweep of Section 4.1, where layers 5 to 8 formed the plateau. The result supports probing intermediate layers instead of the final layer alone, as argued in the layer-anchoring study (Upadhyay et al., 2024), and it explains why the final-layer representation used in many benchmarks underestimates the encoders. The emotion2vec-base probe showed a different profile. The largest weights fell on the output of the modality encoder (layer 0, 0.249) and the first transformer block (0.170), which together carried 0.419 of the total, and the last block received 0.104, whereas the six blocks in between each received 0.075–0.090 against a uniform $1/9 \approx 0.111$. The probe therefore relied mostly on low-level acoustic information instead of the deeper, distilled layers, and the English fold was flatter (layer 0, 0.183). This reliance on shallow layers is consistent with the weak transfer of the encoder across corpora in Section 4.5.

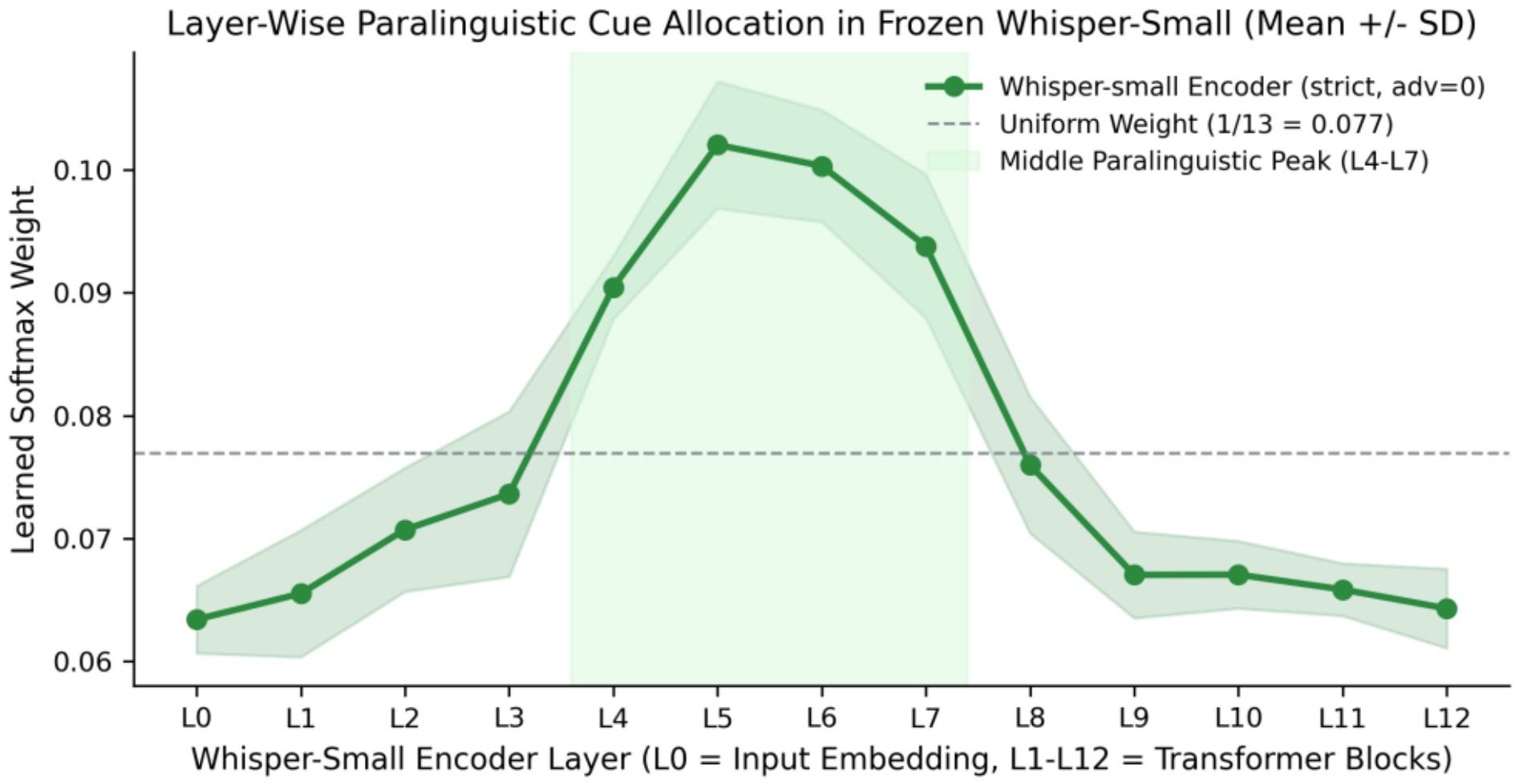

**Fig. 5.** Learned softmax layer weights of the Whisper-small probe under strict LOLO (mean ± SD over three seeds). The dashed line marks the uniform weight 1/13. The shaded band highlights layers 4 to 7.

### *4.10. Computational cost*

Fig. 6 relates accuracy to training time. A probe run over five LOLO folds took 60–95 s on a single T4 GPU once the features were cached, whereas fine-tuning took about 82 min per seed for WavLM-base+ and 152 min per seed for XLS-R, which is roughly 50 to 150 times more. The Whisper probe is the most accurate and also among the cheapest, and it needs a one-off extraction of 13.2 min for the cached layers. The extraction of the nine emotion2vec-base layers took 8.2 min, and its 12 probe runs (two protocols, two adversarial weights, three seeds) took 14.0 min in total. The fine-tuned models are slower and less stable (error bars in Fig. 6) and do not move above the frozen systems. For practitioners with limited compute, caching layer-wise embeddings and training a light probe therefore dominates fine-tuning in this setting.

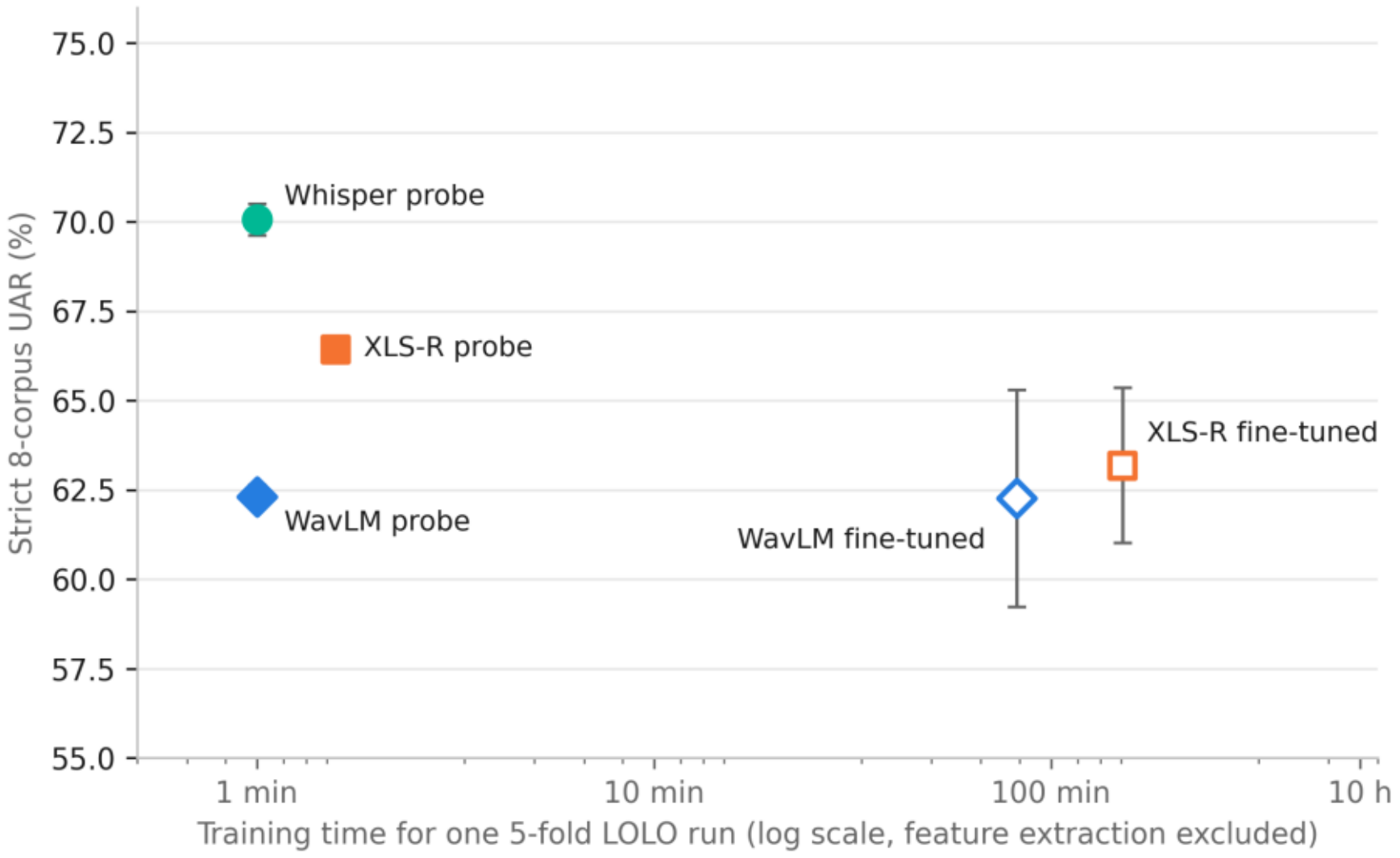

**Fig. 6.** Strict eight-corpus UAR against training time of one five-fold LOLO run (logarithmic scale, feature extraction excluded). Filled markers are frozen probes and open markers are fine-tuned models. Whiskers show the standard deviation across seeds.

### ***4.11. Do emotion cues agree across corpora? (RQ4)***

SHAP importances of the XGB model on eGeMAPS reveal a small set of physically plausible cues for each emotion (Fig. 7). Happy speech was characterised by higher pitch and a wider pitch range, with the 20th–80th percentile range of F0 the most important cue (8.0% of total importance, in the top ten of seven of eight corpora and pushing towards happy in all eight). Angry speech was marked by higher spectral balance (alpha ratio), larger loudness rises and lower harmonics-to-noise ratio. Sad speech showed lower loudness, a narrower pitch range, longer and more variable unvoiced segments, and a higher Hammarberg index, whereas neutral speech was mostly defined by the absence of pitch elevation, with the 80th percentile of F0 pointing away from neutral in all eight corpora (9.7%). Many of these cues are the ones that the acoustic literature on emotion predicts, which supports the validity of the analysis.

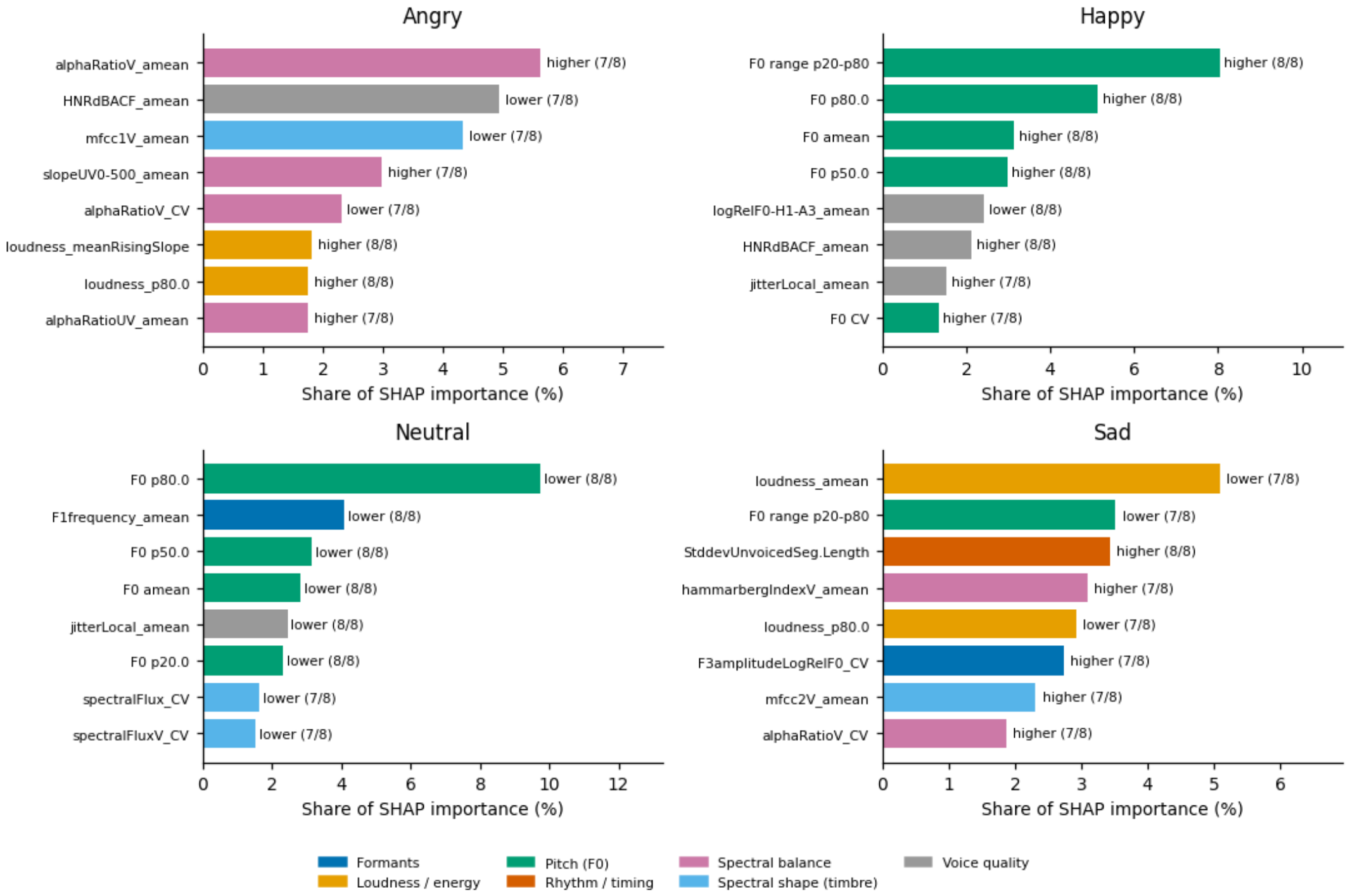

**Fig. 7.** Top eight cues per emotion by share of SHAP importance, averaged over the eight corpora, coloured by acoustic group. The label next to each bar gives the direction of the effect and the number of corpora (out of eight) in which it holds.

Agreement of the complete importance profiles is a different matter (Fig. 8). Across all 88 cues, the rank agreement between corpora was low (Spearman $\rho = 0.09$ for angry, 0.09 for happy, 0.13 for neutral and 0.03 for sad), compared with 0.55–0.61 between folds of the same corpus. Importance profiles are thus reproducible within a corpus but largely corpus-specific. Same-language pairs agreed no better than different-language pairs (0.01–0.07 against 0.03–0.15), which repeats the finding of Section 4.3 for the explanations: language does not explain the agreement. The group shares also varied widely between corpora. The pitch group, for instance, accounted for 26% of the happy importance on average but ranged from 7% to 76%, and for neutral speech from 9% to 95%.

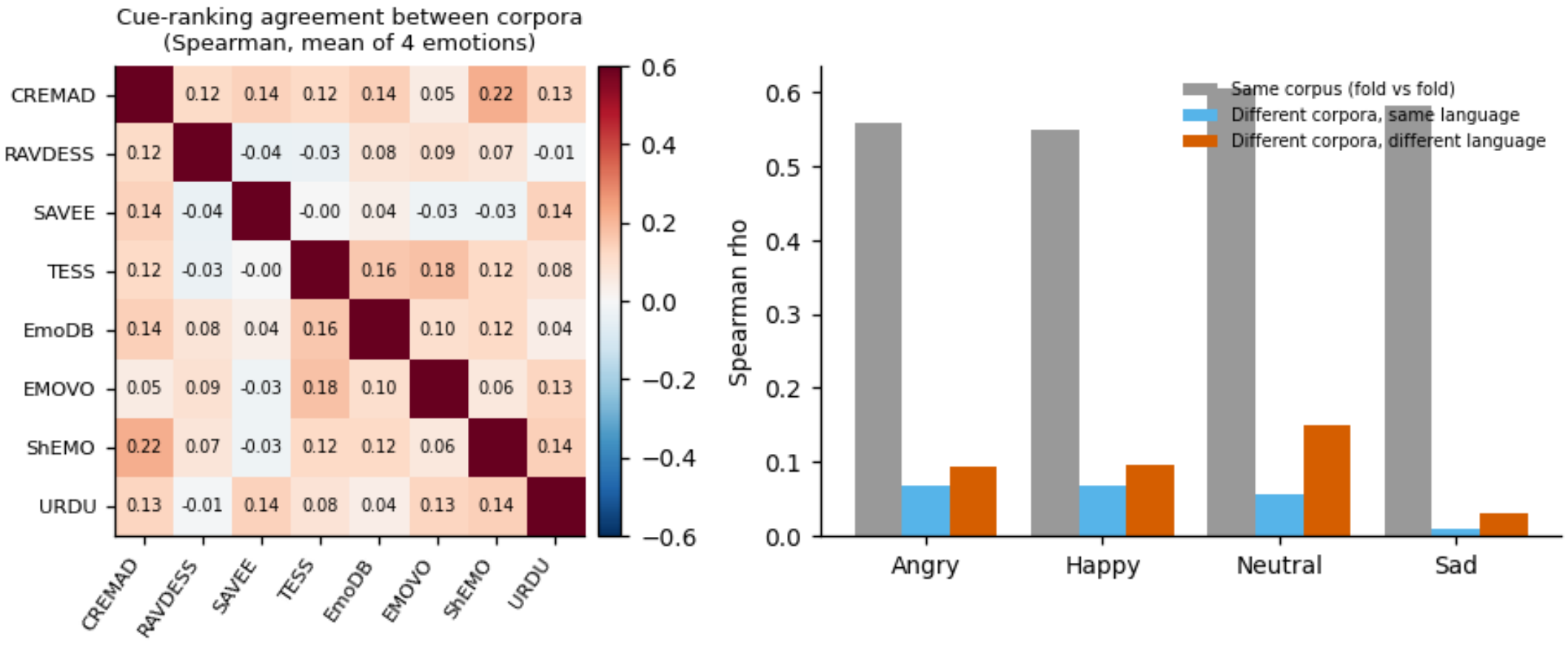

**Fig. 8.** Agreement of cue rankings between corpora. Left: Spearman correlation between the 88-cue importance rankings of each corpus pair (mean over the four emotions). Right: mean agreement for folds of the same corpus, for corpus pairs of the same language and for corpus pairs of different languages.

Rank agreement at the level of clusters and groups looked considerably higher (0.34–0.71 for the summed importance of 15 correlated-cue clusters and seven groups), but this comparison is misleading, because units of unequal size produce correlated importance totals by construction. A size-aware baseline that randomly partitions the 88 cues into units of the same sizes removes this artefact. Under that baseline, the per-cue agreement for clusters (0.08–0.27) and groups (0.07–0.28) did not exceed the 95th percentile of random partitions for any emotion (permutation $p = 0.06–0.72$ for the per-cue statistic and 0.10–0.89 for summed importance). The size-aware analysis thus does not support a claim of shared cue structure across corpora beyond the handful of consistent directions in Fig. 7. Explanations derived from one corpus should not be presented as universal, and the cues that do replicate are mainly pitch- and energy-related.

### *4.12. Summary of statistical evidence*

Table 8 collects the confirmatory and the most informative exploratory comparisons, including those that involve emotion2vec-base. Only the advantage of Whisper over WavLM-base+ survives correction within the confirmatory family. The comparison with fine-tuned XLS-R and the calibration gain for Whisper are consistent in direction but not significant after Holm correction, and all remaining contrasts are exploratory. With eight corpora, the exact test cannot return a p-value below 0.0078, so the corrected family can reach significance only if the effect has the same sign on every corpus. This is a conservative standard, and the reported confidence intervals and win counts should be read alongside the p-values.

**Table 8.** Paired comparisons of eight-corpus UAR (percentage points; first-named system minus second-named system).

| ID | Comparison (strict, unless stated) | Δ | 95% CI | Wins | p | Family |
|---|---|---|---|---|---|---|
| C1 | Whisper vs WavLM probe | +7.7 | [4.4, 11.8] | 8/8 | 0.023† | confirm. |
| C2 | Whisper vs XLS-R fine-tuned | +6.9 | [1.3, 13.2] | 6/8 | 0.109† | confirm. |
| C3 | Whisper, corpus-z vs strict | +4.8 | [1.1, 8.6] | 6/8 | 0.109† | confirm. |
| E1 | Whisper vs XLS-R probe | +3.6 | [−2.2, 10.0] | 5/8 | 0.461‡ | explor. |
| E2 | Whisper vs WavLM fine-tuned | +7.8 | [3.2, 13.1] | 7/8 | 0.016‡ | explor. |
| E3 | XLS-R probe vs XLS-R fine-tuned | +3.2 | [−3.8, 9.9] | 5/8 | 0.461‡ | explor. |
| E4 | WavLM probe vs WavLM fine-tuned | +0.0 | [−3.3, 3.7] | 4/8 | 0.945‡ | explor. |
| E5 | XLS-R vs WavLM probe | +4.1 | [−1.1, 8.7] | 7/8 | 0.148‡ | explor. |
| E6 | emotion2vec vs Whisper probe | −10.7 | [−14.8, −6.7] | 0/8 | 0.008‡ | explor. |
| E7 | emotion2vec vs XLS-R probe | −7.0 | [−12.2, −2.2] | 1/8 | 0.039‡ | explor. |
| E8 | emotion2vec vs WavLM probe | −2.9 | [−7.5, 1.2] | 3/8 | 0.313‡ | explor. |
| E9 | emotion2vec, corpus-z vs strict | +10.3 | [5.7, 14.5] | 8/8 | 0.008‡ | explor. |
| E10 | emotion2vec, GRL 0.1 vs 0.0 | +1.4 | [−0.2, 3.1] | 6/8 | 0.195‡ | explor. |

Δ: mean difference over the eight corpora. Wins: corpora with a positive difference. † Holm-adjusted exact Wilcoxon p-value over the three-comparison confirmatory family . ‡ Unadjusted exact Wilcoxon p-value of an exploratory comparison. Confidence intervals are bootstrap intervals over corpora. After Holm correction over the five emotion2vec contrasts (E6–E10), E6 and E9 remain significant (adjusted $p = 0.039$), whereas E7, E8 and E10 do not (0.117, 0.391 and 0.391).

# 5. Discussion

## *5.1. Interpretation of the findings*

The results shift the diagnosis of cross-lingual SER failure away from language and towards the corpus. Same-language transfer between two different corpora was no easier than transfer between two languages (Section 4.3), and a label-free per-corpus standardisation recovered between 4.8 and 10.3 points for every frozen backbone, which is comparable to the gap between the weakest and the strongest backbone in the strict setting (10.7 points). This pattern is what a corpus-offset account predicts. If recording channels, speaker pools and elicitation scripts shift the feature distribution of a corpus as a whole, then removing the corpus mean and variance cancels a large part of the shift, whereas a change of language alone should leave the same-language pairs with a clear advantage. The explanation analysis points the same way. Cue rankings were reproducible within a corpus but largely corpus-specific, and the apparent agreement at the level of cue groups disappeared under a size-aware baseline (Section 4.11).

The backbone comparison suggests a more careful reading than a simple leaderboard. Whisper-small, which is smaller than XLS-R 300M and was trained for recognition and translation, was the strongest backbone in strict mode, in line with earlier reports on less common corpora (Osman et al., 2024). Its advantage was nevertheless concentrated in the English corpora CREMA-D and TESS, and it vanished after calibration. A plausible reading is that the supervised pretraining of Whisper on very large and acoustically diverse data makes its mid-level layers more invariant to channel and corpus offsets, so that the encoder needs less help from calibration, while the self-supervised encoders encode more corpus-specific information and gain more from it. The present design cannot separate the effects of model size, data volume, supervision and language coverage, and the claim should be tested with encoders of matched size. The mid-depth peak in the learned layer weights (Section 4.9) is consistent with the layer-wise findings for speech foundation models more generally (Pasad et al., 2021; Upadhyay et al., 2024), and it implies that benchmarks restricted to the final layer understate the information available in the encoders.

The inclusion of a speech-emotion-specific encoder qualifies the expectation that pretraining aimed at emotion should transfer better. emotion2vec-base was the weakest backbone in strict mode, significantly below Whisper and not better than WavLM-base+, and its deficit was concentrated in the English corpora. Its learned layer weights favoured the lowest layers, which suggests that the emotion-oriented distillation did not make the deeper layers more invariant to the corpus. Only the base-sized pretrained-only checkpoint was evaluated, so the result should not be generalised to larger emotion-specific models or to the variant fine-tuned on emotion labels, but it supports the view that the domain of pretraining data and the amount of supervision matter more than an emotion-oriented objective alone. After standardisation the encoder recovered to the level of WavLM-base+, which again points to corpus offsets as the main obstacle.

Fine-tuning and adversarial training did not pay off. Fine-tuned models cost 50 to 150 times more training time than the probes, varied more across seeds and did not exceed their frozen counterparts, and the domain-adversarial head had no measurable effect. With only four classes, eight corpora and a handful of speakers in several of them, end-to-end adaptation of a 95 M or 300 M parameter encoder is prone to overfit the source corpora, and the corpus-specific offsets that the adversarial branch is supposed to remove are already removed more directly by input standardisation. This does not rule out that carefully regularised fine-tuning, parameter-efficient adaptation (Han et al., 2024; Ma et al., 2025) or larger and more diverse training data would help, but it shows that a frozen probe with calibration is a strong baseline that such methods must exceed.

### *5.2. Practical implications*

Three recommendations follow for the design and reporting of SER systems and benchmarks. First, results should be reported in both strict and calibrated form. A leaderboard that mixes the two credits a representation with a gain that a simple normalisation step provides, and a deployment that can collect even a small unlabeled sample from the target domain should apply that step before considering a larger model. Second, a frozen probe over mid-depth layers of a strong pretrained encoder offers the best trade-off between accuracy, stability and cost in the evaluated setting, and layer-wise embeddings can be cached once and reused for many experiments. Third, training data should be chosen for diversity of speakers and recording conditions instead of language coverage alone, because a mixture of languages was a safer source than a single poorly matched corpus but did not replace a well-matched one. For explanation, cue rankings obtained on a single corpus should not be presented as general, and only cues that replicate in direction across corpora, such as pitch height and range for happy speech or loudness for sad speech, deserve the label of robust indicators.

### ***5.3. Limitations and future work***

Several limitations constrain these conclusions. The corpora are acted or semi-natural, and only four shared classes were used, so spontaneous emotion, dimensional labels and the classes that are missing from some corpora (such as fear and disgust) are not covered. XLS-R (300 M parameters) is larger than WavLM-base+, emotion2vec-base and the Whisper-small encoder, which confounds model size with pretraining language coverage and supervision, and larger members of each family were not evaluated. The emotion2vec-base comparisons were added after the main analysis and are exploratory. With eight corpora, the exact Wilcoxon test cannot return a p-value below 0.0078, and the four English corpora share one training set in the English fold and are not fully independent. Only the comparison between Whisper and WavLM-base+ survives Holm correction, and the confirmatory family was fixed after the results had first been inspected, which weakens its confirmatory status. Speaker identity in the URDU corpus is confounded with emotion, so that speaker-disjoint validation within it is approximate, and several corpora contain very few speakers (two in TESS and four in SAVEE), which limits what can be concluded about speaker generalisation. Three seeds give only rough estimates of seed variance, and fine-tuning was run with a single set of hyperparameters that was never tuned. The fusion experiment was an independent run with its own baselines and was not tested for significance. Finally, the class-wise error analysis uses the predictions of one seed for the frozen probes and pools three seeds for the fine-tuned models. Future work should add spontaneous and naturalistic corpora, larger encoders of matched size, parameter-efficient fine-tuning, test-time adaptation (Dong et al., 2026) and a prospective, pre-registered statistical plan.

## 6. Conclusion

A leave-one-language-out benchmark over eight corpora and five languages shows that same-language transfer offers no advantage over cross-language transfer, which points to corpus effects as the dominant obstacle to cross-lingual SER. Under an identical frozen probe, Whisper-small outperformed WavLM-base+ by 7.7 UAR points on every corpus, whereas its difference from XLS-R was concentrated in two English corpora and was not statistically reliable. The speech-emotion-specific emotion2vec-base reached 59.4% in strict mode and did not generalise better than the general-purpose encoders. Label-free per-corpus standardisation added 4.8 to 10.3 points to every frozen backbone and lifted WavLM to the strict-mode level of Whisper, and late fusion of Whisper and XLS-R reached 77.3% UAR after standardisation. Fine-tuning and domain-adversarial training required far more compute without improving on frozen probes. An explanation analysis with SHAP showed that only a few pitch- and energy-related cues keep a consistent direction across corpora, and that the agreement of complete cue rankings is low and not above chance at the level of groups once unit size is controlled. Future SER benchmarks should report strict and calibrated results side by side, should include matched same-language comparisons, and should treat corpus-level standardisation with a frozen mid-layer probe as a baseline that any new representation or adaptation method has to exceed.

## CRediT authorship contribution statement

**M Azeem ud din Babar:** Conceptualization, Methodology, Software, Investigation, Formal analysis, Writing – original draft.

**Syeda Qanitah Naqvi:** Methodology, Software, Data curation, Validation, Visualization.

**Haider Javed:** Investigation, Formal analysis, Resources, Writing – review & editing.

**Hafiz Arslan Ramzan:** Methodology, Validation, Supervision, Writing – review & editing.

**Sadia Ramzan:** Data curation, Visualization, Writing – review & editing.

**Ilyos Kuldoshev:** Conceptualization, Project administration, Writing – review & editing.

## Declaration of competing interest

The authors declare that they have no known competing financial interests or personal relationships that could have appeared to influence the work reported in this paper.

## Funding

This research did not receive any specific grant from funding agencies in the public, commercial, or not-for-profit sectors.

## Data availability

All code, notebooks, metadata files with split definitions, result tables, statistical outputs and figures that support this study are available at https://doi.org/10.5281/zenodo.24711940 (archived release of https://github.com/hmarslan234-collab/cross-lingual-ser-benchmark). The layer-wise embeddings of the four encoders (WavLM-base+, XLS-R 300M, Whisper-small and emotion2vec-base) and the eGeMAPS features can be regenerated with the released code. The emotional speech corpora are third-party resources that cannot be redistributed; they are available from their original providers (CREMA-D, RAVDESS, SAVEE, TESS, EmoDB, EMOVO, ShEMO and the Urdu corpus), and the released metadata files list the file identifiers, speakers, labels and fold assignments needed to reconstruct every experiment.